\documentclass[letterpaper]{article} % DO NOT CHANGE THIS
\usepackage[preprint]{aaai2027}  % DO NOT CHANGE THIS
\usepackage[hyphens]{url}  % DO NOT CHANGE THIS
\usepackage{graphicx} % DO NOT CHANGE THIS
\usepackage{natbib}  % DO NOT CHANGE THIS AND DO NOT ADD ANY OPTIONS TO IT
\usepackage{caption} % DO NOT CHANGE THIS AND DO NOT ADD ANY OPTIONS TO IT
\usepackage{booktabs}
\usepackage{amsmath}
\usepackage{amssymb} % for \checkmark
\usepackage{multirow}

\title{RCGOcc: Scale-Adaptive Gaussian Splatting for Radar-Camera 3D Occupancy Prediction}
\author{
    Geunju Baek\equalcontrib, Geonho Bang\equalcontrib, Dongyoung Lee, Eunho Lee, Wonjun Jeong,\\
    Jun Won Choi\corresponding
    }
\affiliations{
    Seoul National University, Seoul, Republic of Korea\\

    \{gjbaek, ghbang, dylee, ehlee, wjjeong\}@adr.snu.ac.kr, junwchoi@snu.ac.kr
}

\begin{document}

\maketitle

\begin{abstract}
Reliable 3D semantic occupancy prediction is essential for autonomous driving.
Despite recent advances in camera-based methods, depth ambiguity and adverse imaging conditions remain challenging, motivating radar-camera fusion to exploit radar's direct range measurements and environmental robustness.
However, existing radar-camera occupancy methods primarily focus on multimodal fusion, leaving spatial representations and temporal fusion insufficiently tailored to occupancy prediction.
Consequently, representational capacity is allocated according to occupied volume rather than the geometric detail required by scene elements, while temporal fusion either fails to align moving objects or retains only part of the scene.
We propose RCGOcc, a Gaussian-based radar-camera framework with Scale-aware Gaussian Splitting (SGS), Multi-Scale Splatting (MSS), and Group-wise Temporal Merging (GTM). 
SGS and MSS construct a scale-adaptive representation: SGS allocates different numbers of primitives according to object scale, while MSS iteratively applies SGS at progressively finer voxel resolutions and fuses the resulting features across voxel scales.
GTM aligns past Gaussians using ego motion and predicted velocities, then merges redundant Gaussians within each scale group into a compact set.
RCGOcc achieves state-of-the-art performance on OmniHD-Scenes, outperforming the previous best radar-camera method by $\mathbf{+4.4}$ SC~IoU and $\mathbf{+4.0}$ mIoU, and further demonstrates its applicability to conventional radar on Occ3D-nuScenes.
\end{abstract}

% % Uncomment the following to link to your code, datasets, an extended version or similar.
% % You must keep this block between (not within) the abstract and the main body of the paper.

\section{Introduction}
\label{sec:introduction}
Autonomous driving requires a comprehensive understanding of the surrounding 3D scene, including objects with diverse shapes and scales, background structures, and free space.
3D semantic occupancy prediction has emerged as a unified scene representation for this purpose, discretizing the scene into voxels and assigning each voxel an occupancy state and semantic label~\cite{occ3d,openoccupancy}.

Recent progress in semantic occupancy prediction has been driven primarily by multi-view camera-based methods~\cite{tpvformer,surroundocc,protoocc}.
Although cameras provide rich semantic information, estimating 3D geometry from images remains challenging due to depth ambiguity, occlusion, and adverse imaging conditions.
In contrast, radar provides direct range and Doppler measurements and is less sensitive to illumination changes and adverse weather conditions~\cite{radarocc,4drcocc}.
These complementary properties have motivated extensive research on radar-camera fusion for 3D object detection~\cite{centerfusion,crtfusion,rctdistill}.

Following these advances, radar-camera fusion has been extended to 3D semantic occupancy prediction~\cite{occfusion,licrocc,teocc,4drcocc}.
Unlike 3D object detection, which localizes a sparse set of object instances, semantic occupancy predicts dense geometry and semantics throughout the 3D scene, requiring spatial representations and temporal fusion strategies tailored to dense prediction.

However, existing occupancy methods still face challenges in efficiently representing scene structures and preserving scene context over time.
Spatially, dense voxel grids discretize the scene at a uniform resolution, incurring substantial computational and memory costs in largely empty space, whereas octrees reduce this overhead through hierarchical refinement of selected regions~\cite{surroundocc,occformer,octreeocc}.
Sparse representations reduce redundancy by pruning voxel queries based on occupancy confidence or encoding the scene with compact sets of queries, points, or Gaussians~\cite{sparseocc,opus,osp,gaussianformer,gaussianformer2}.
While these designs improve efficiency, they generally allocate representational capacity based on confidence scores or a fixed number of primitives rather than the geometric detail required by scene elements.

Temporally, occupancy prediction requires preserving past scene context in a compact memory while accounting for object motion.
Existing methods fuse historical BEV or voxel features through convolution~\cite{fbocc,panoocc} or attend to feature memories through deformable attention~\cite{s2tpvformer,viewformer}.
While effective, their computational and memory costs grow with history length, and moving objects may remain misaligned.
More recently, S2GO~\cite{s2go} forms a compact memory from a small set of high-opacity queries selected with a distance-based margin to reduce spatial redundancy, which may limit scene coverage.

To address these limitations, we propose RCGOcc, a Gaussian-based radar-camera framework that adapts its representational capacity to the scene structure while constructing compact, motion-aligned temporal features using memory banks.
Specifically, the framework first identifies occupied regions and allocates different numbers of Gaussian primitives according to predicted object scales.
To this end, we adopt a coarse-to-fine refinement strategy that progressively increases voxel resolution across decoder layers.

RCGOcc consists of three main components: Scale-aware Gaussian Splitting (SGS), Multi-Scale Splatting (MSS), and Group-wise Temporal Merging (GTM).
SGS uses splatted features to group occupied voxels by object scale and splits selected foreground Gaussians into scale-dependent numbers of primitives, enabling scale-adaptive Gaussian allocation.
MSS iteratively applies SGS at progressively finer voxel resolutions and fuses the resulting features to refine object geometry and boundaries.
GTM aligns past Gaussians to the current frame using ego motion and predicted velocities, then merges redundant Gaussians within each scale group into a compact, motion-aligned set.
It further refines the merged set through current-frame occupancy reconstruction to improve consistency with current observations.

We evaluate RCGOcc on the OmniHD-Scenes benchmark~\cite{omnihd}, which provides surround-view 4D imaging radar data and includes driving scenarios under adverse conditions.
RCGOcc achieves state-of-the-art performance on the test set, surpassing the previous best radar-camera method by $\mathbf{+4.4}$ SC~IoU and $\mathbf{+4.0}$ mIoU, with consistent gains across small dynamic objects and large structures.
On Occ3D-nuScenes~\cite{occ3d}, it further outperforms the strongest radar-camera baseline by $\mathbf{+1.7}$ mIoU, demonstrating its applicability to conventional radar.

Our contributions are summarized as follows:
\begin{itemize}
    \item We propose RCGOcc, a Gaussian-based radar-camera fusion framework for 3D semantic occupancy prediction that adapts Gaussian allocation to scene-element scale and integrates past observations into a compact, motion-aligned Gaussian representation.

    \item We introduce SGS, MSS, and GTM. SGS splits Gaussians into object-scale-dependent numbers of primitives, MSS iteratively applies SGS across multiple voxel scales and fuses the resulting features, and GTM aligns and merges redundant Gaussians from past frames within object-scale groups into a compact set.

    \item We achieve state-of-the-art radar-camera performance on both OmniHD-Scenes and Occ3D-nuScenes.
\end{itemize}

\begin{figure*}[t]
    \centering
    \includegraphics[width=0.85\textwidth]{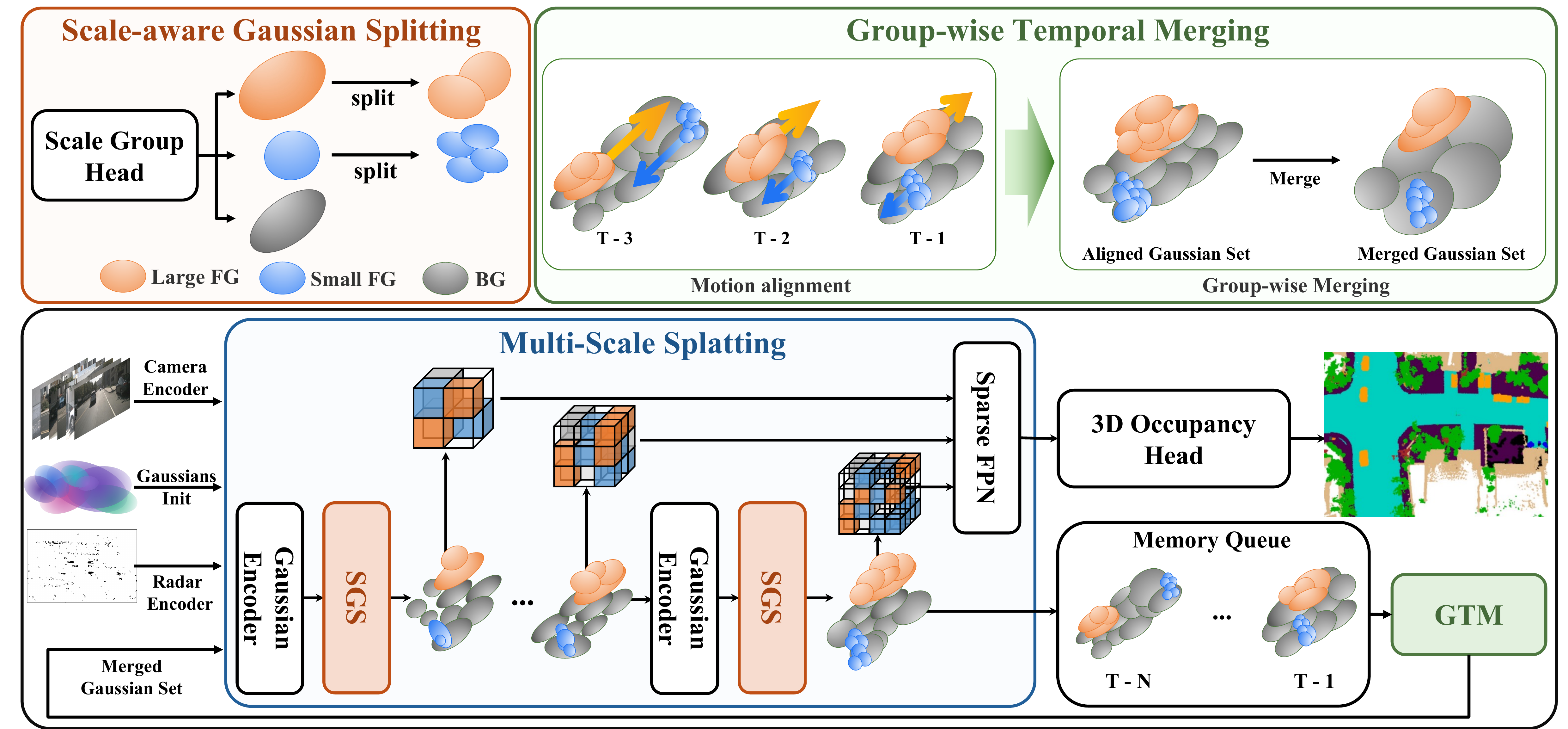}
    \caption{Overall architecture of RCGOcc.
    The framework refines 3D Gaussians through an $L$-layer decoder.
    SGS groups occupied voxels by object scale and splits selected foreground Gaussians, MSS iteratively applies SGS at finer voxel resolutions and fuses features across voxel scales, and GTM aligns past Gaussians and merges redundant ones into a compact set.
    }
    \label{fig:overall}
\end{figure*}

\section{Related Work}
\label{sec:relatedwork}

\subsection{Camera-Based 3D Semantic Occupancy Prediction}
Recent studies on camera-based 3D semantic occupancy prediction have explored various spatial representations and temporal fusion strategies.
Dense voxel grids explicitly encode spatial structures, but their memory costs increase rapidly with resolution~\cite{surroundocc,occformer}.
To reduce this overhead, existing methods employ sparse queries~\cite{voxformer,sparseocc,opus,osp}, hierarchical octree structures~\cite{octreeocc}, or Gaussian-based representations~\cite{gaussianformer,gaussianformer2}.
However, these approaches largely allocate representational capacity based on occupied volume or occupancy confidence without explicitly considering the geometric detail required by different object scales.
Similar challenges arise in temporal aggregation.
Methods that aggregate dense historical features~\cite{fbocc,panoocc,s2tpvformer,viewformer} incur substantial computational costs and handle object motion implicitly.
S2GO~\cite{s2go} reduces this overhead by propagating high-opacity queries selected with a distance-based margin, but retains only a subset of the current-frame representation.
RCGOcc instead allocates Gaussian primitives according to object scale and merges historical Gaussians within scale groups to preserve foreground and background context in a compact memory.

\subsection{Radar-Camera 3D Semantic Occupancy Prediction}
Radar-camera occupancy methods fuse complementary sensor cues but largely rely on dense spatial representations and temporal fusion schemes adapted from 3D object detection.
Existing methods integrate multimodal features, leverage 4D radar geometry, or distill structural knowledge from LiDAR-camera teachers~\cite{occfusion,4drcocc,licrocc}.
TEOcc introduces a training-time temporal enhancement branch, while MetaOcc combines hierarchical multi-scale spatiotemporal fusion with radar height modeling~\cite{teocc,metaocc}.
Doracamom further aggregates historical features through parallel BEV and voxel branches~\cite{doracamom}.
These frameworks aggregate dense BEV or voxel features over time without explicit object motion compensation, incurring computational and memory costs that grow with spatial resolution and history length.
RCGOcc instead represents the scene with a compact, scale-adaptive Gaussian set and maintains temporal context by aligning and merging historical Gaussians within scale groups.

\section{Method}
\label{sec:method}

The overall architecture of RCGOcc is illustrated in Fig.~\ref{fig:overall}.
Given multi-view images and radar points, RCGOcc encodes both modalities and represents the scene with 3D Gaussians refined by an $L$-layer decoder.
It comprises three modules: Scale-aware Gaussian Splitting (SGS), Multi-Scale Splatting (MSS), and Group-wise Temporal Merging (GTM).
At each decoder layer, SGS groups occupied voxels by object scale and splits selected foreground Gaussians accordingly, while MSS iteratively applies SGS at progressively finer voxel resolutions and aggregates features across voxel scales.
Across frames, GTM aligns past Gaussians to the current frame and merges redundant observations into a compact Gaussian set.
\begin{figure*}[t]

    \centering

    \includegraphics[width=0.85\textwidth]{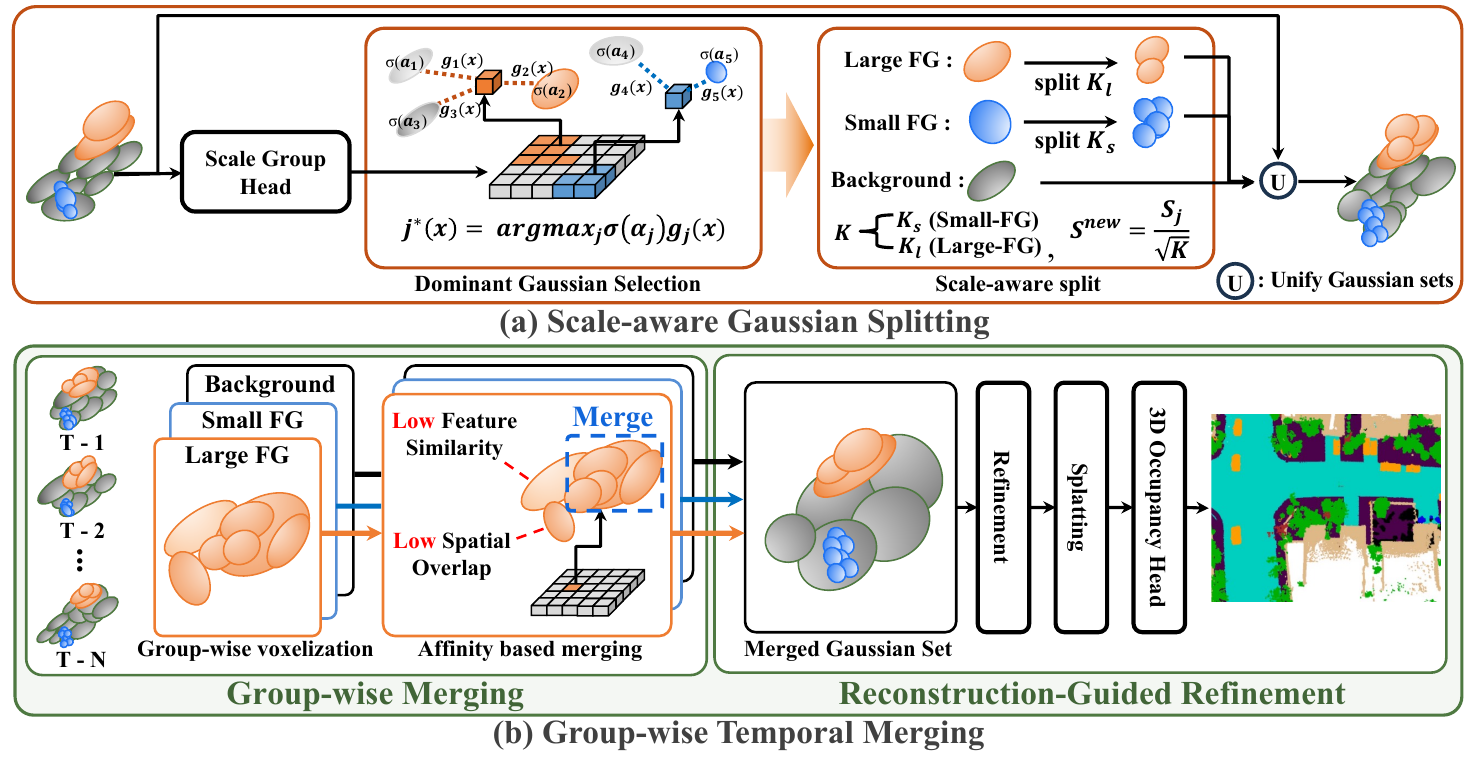}
    \caption{Details of SGS and GTM.
    (a) SGS groups occupied voxels by object scale and splits selected foreground Gaussians into different numbers of primitives.
    (b) GTM aligns past Gaussians, merges redundant observations within object-scale groups, and refines the merged set through current-frame reconstruction.}
    \label{fig:method}

\end{figure*}

\subsection{Preliminaries}
\label{sec:preliminary}
Following prior radar-camera occupancy methods~\cite{metaocc,doracamom}, we extract multi-scale image features $\{\mathbf{F}^{\mathrm{img}}_{s}\}_{s=1}^{S}$ from $N$ surround-view images using a ResNet-50 with an FPN, where $\mathbf{F}^{\mathrm{img}}_{s}\in\mathbb{R}^{N\times C_I\times H_s\times W_s}$.
A pillar-based radar encoder produces BEV features, which are lifted to a 3D voxel feature map $\mathbf{F}^{\mathrm{rad}}\in\mathbb{R}^{C_R\times X\times Y\times Z}$.
RCGOcc represents the scene with a learnable Gaussian set $\mathcal{G}=\{G_j\}_{j=1}^{N_g}$, which is iteratively refined by the decoder.
Each Gaussian $G_j=(\boldsymbol{\mu}_j,\mathbf{s}_j,\mathbf{r}_j,\alpha_j,\mathbf{f}_j,\mathbf{v}_j)$ contains a mean $\boldsymbol{\mu}_j\in\mathbb{R}^{3}$, scale $\mathbf{s}_j\in\mathbb{R}^{3}$, rotation quaternion $\mathbf{r}_j\in\mathbb{R}^{4}$,
opacity logit $\alpha_j\in\mathbb{R}$, feature $\mathbf{f}_j\in\mathbb{R}^{D}$, and velocity $\mathbf{v}_j\in\mathbb{R}^{2}$.

At decoder layer $l$, Gaussian $G_j$ defines $P$ sampling points,
\begin{equation}
\mathcal{Q}_j^{(l)}
=
\left\{
\boldsymbol{\mu}_j^{(l)}
+
\Delta_{jp}^{(l)}
\right\}_{p=1}^{P},
\end{equation}
where the offsets $\Delta_{jp}^{(l)}$ are predicted from $\mathbf{f}_j^{(l)}$.
The Gaussian feature is updated through modality-specific deformable cross-attention~\cite{deformabledetr} as 
\begin{equation}
\hat{\mathbf{f}}_j^{(l)}
=
\mathbf{f}_j^{(l)}
+
\sum_{M\in\{R,I\}}
\mathrm{DCA}_M
\left(
\mathbf{f}_j^{(l)},
\mathbf{F}_M,
\phi_M(\mathcal{Q}_j^{(l)})
\right),
\end{equation}
where $\mathbf{F}_R=\mathbf{F}^{\mathrm{rad}}$ and $\mathbf{F}_I=\{\mathbf{F}^{\mathrm{img}}_s\}_{s=1}^{S}$.
The mappings $\phi_R$ and $\phi_I$ transform the sampling points to the radar voxel grid and camera views, respectively.
Each Gaussian also attends to the past Gaussian set through temporal cross-attention~\cite{streampetr}.
The updated Gaussians are quantized onto the voxel grid according to their means, and a 3D submanifold sparse convolution~\cite{submanifold} aggregates neighboring Gaussian features to obtain the next-layer features.
These features are used to predict residuals for the Gaussian means, scales, rotations, opacity logits, and velocities.

\subsection{Scale-aware Gaussian Splitting}
\label{sec:sgs}
As illustrated in Fig.~\ref{fig:method}(a), SGS groups occupied voxels by object scale using splatted features and splits selected foreground Gaussians into different numbers of primitives.

\noindent\textbf{Gaussian Splatting.} 
At each decoder layer, we splat the refined Gaussians onto a voxel grid to obtain a class-agnostic occupancy map and voxel features.
We omit the layer superscript for clarity.
The covariance matrix of each Gaussian $G_j$ is defined by its scale and rotation as
\begin{equation}
\boldsymbol{\Sigma}_j
=
\mathbf{R}_j
\mathbf{S}_j
\mathbf{S}_j^\top
\mathbf{R}_j^\top,
\end{equation}
where $\mathbf{R}_j$ is the rotation matrix corresponding to $\mathbf{r}_j$, and
$\mathbf{S}_j=\operatorname{diag}(\mathbf{s}_j)$.
The spatial weight of $G_j$ at voxel location $\mathbf{x}$ is given by 
\begin{equation}
g_j(\mathbf{x})
=
\exp
\left(
-\tfrac{1}{2}
(\mathbf{x}-\boldsymbol{\mu}_j)^\top
\boldsymbol{\Sigma}_j^{-1}
(\mathbf{x}-\boldsymbol{\mu}_j)
\right).
\end{equation}

The class-agnostic occupancy probability is computed through opacity compositing as
\begin{equation}
o(\mathbf{x})
=
1-\prod_{j=1}^{N_g}
\bigl(1-\sigma(\alpha_j)g_j(\mathbf{x})\bigr),
\end{equation}
where $\sigma$ denotes the sigmoid function.
During training, we supervise $o(\mathbf{x})$ with class-agnostic voxel occupancy labels to capture occupied scene structures.
For feature rendering, we define the locally active Gaussian set as
$\mathcal{A}(\mathbf{x})
=
\{j\mid\sigma(\alpha_j)g_j(\mathbf{x})\geq\tau_a\}$
and compute the voxel feature by
\begin{equation}
\mathbf{V}(\mathbf{x})
=
\sum_{j\in\mathcal{A}(\mathbf{x})}
g_j(\mathbf{x})\mathbf{f}_j.
\end{equation}

\noindent\textbf{Gaussian Splitting.} A lightweight MLP classifies each voxel as small foreground, large foreground, or background based on $\mathbf{V}(\mathbf{x})$.
For each foreground voxel, we select the Gaussian with the highest weighted contribution as
\begin{equation}
j^{\star}(\mathbf{x})
=
\arg\max_{j}\;
\sigma(\alpha_j)g_j(\mathbf{x}).
\end{equation}
For Gaussians selected by multiple voxels, we determine their object-scale groups by voting and split each Gaussian only once.
The assigned group determines the split count: $K_s$ for small foreground and $K_l$ for large foreground, where $K_s\geq K_l$.

Unlike prior methods that use a fixed number of Gaussians~\cite{gaussianformer,gaussianformer2} or generate a fixed number of primitives~\cite{s2go}, SGS varies the number of child Gaussians according to object scale.
For each selected parent $G_{j^{\star}}$, an MLP predicts residuals for the mean, rotation, opacity logit, and feature of its $K\in\{K_s,K_l\}$ child Gaussians.
Each child inherits the parent velocity and uses a scale of $\mathbf{s}_{j^{\star}}/\sqrt{K}$, reducing its covariance by a factor of $K$.
The children are appended alongside the parent, yielding scale-adaptive Gaussian allocation.

\subsection{Multi-Scale Splatting}
\label{sec:mss}
MSS iteratively applies SGS across decoder layers at progressively finer voxel resolutions.
This coarse-to-fine design allows later layers to resolve object shapes and boundaries that remain ambiguous at coarser voxel scales.
At layer $l$, the refined Gaussian set
$\mathcal{G}^{(l)}=\{G_j^{(l)}\}_{j=1}^{N_g^{(l)}}$
is splatted onto a voxel grid of size
$X_l \times Y_l \times Z_l$
to produce an occupancy map $o^{(l)}$ and voxel features $\mathbf{V}^{(l)}$.
\begin{table*}[t]
\centering

{\small
\setlength{\tabcolsep}{1mm}

\begin{tabular}{@{}l|c|cc|ccccccccccc|c@{}}
\toprule
\multicolumn{1}{@{}c|}{Method}
& Mod.
& SC IoU
& mIoU
& Car
& Ped.
& Rid.
& LVeh.
& Cyc.
& Obs.
& Fen.
& Drv.
& Side.
& Veg.
& Man.
& FPS \\
\midrule

GaussianFormer-2$^{\ast}$~\cite{gaussianformer2}
& C & 26.9 & 14.9 & 19.6 & 5.0 & 13.4 & 16.5
& 2.6 & 4.1 & 21.0 & 48.8 & 18.0 & 12.7 & 2.8 & 3.1 \\

PanoOcc$^{\dagger}$~\cite{panoocc}
& C & 26.4 & 15.2 & 22.4 & 5.9 & 13.6 & 18.0
& 3.1 & 3.4 & 21.5 & 50.5 & 15.9 & 11.2 & 1.8 & -- \\

BEVFormer-T$^{\dagger}$~\cite{bevformer}
& C & 28.4 & 16.2 & 22.7 & 5.5 & 14.7 & 18.2
& 3.1 & 3.9 & 21.5 & 48.2 & 17.6 & 17.8 & 5.5 & -- \\

\midrule

M-CONet~\cite{openoccupancy}
& C+R & 27.7 & 16.1 & 25.2 & 3.4 & 17.5 & 21.5
& 0.9 & 0.6 & 29.9 & 34.5 & 14.9 & 19.6 & 9.0 & -- \\

% BEVFusion\cite{bevfusion}
% & C+R & 27.0 & 16.2 & 27.0 & 4.8 & 21.7 & 21.6
% & 1.6 & 2.8 & 25.2 & 44.4 & 12.3 & 13.1 & 4.3 & -- \\

GaussianFormer3D$^{\ast}$~\cite{gaussianformer3d}
& C+R & 27.7 & 17.0 & 22.1 & 6.6 & 17.4 & 20.2
& 2.5 & 5.3 & 28.4 & 48.4 & 17.7 & 13.8 & 4.2 & \underline{8.0} \\

TEOcc$^{\dagger}$~\cite{teocc}
& C+R & 32.3 & 17.7 & 26.8 & 5.0 & 19.2 & 21.9
& 1.7 & 2.9 & 26.9 & 48.0 & 13.9 & 21.1 & 7.5 & -- \\

MetaOcc-S~\cite{metaocc}
& C+R & 31.5 & 20.9 & 26.9 & 7.2 & 23.4 & 23.6
& 4.0 & 5.9 & 37.2 & 49.1 & 19.4 & 21.0 & 12.5 & -- \\

MetaOcc$^{\dagger}$~\cite{metaocc}
& C+R & 32.8 & 21.7 & 27.5 & 8.8 & 24.1 & 23.4
& 4.8 & 6.5 & 38.8 & 50.3 & 19.9 & 21.9
& \underline{13.2} & -- \\

Doracamom-S~\cite{doracamom}
& C+R & 31.5 & 19.5 & 30.1 & 6.7 & 23.6 & 24.3
& 2.9 & 6.6 & 25.8 & 49.7 & 16.5 & 19.6 & 8.7 & 4.8 \\

Doracamom$^{\dagger}$~\cite{doracamom}
& C+R & 34.0 & 21.8 & 30.8 & 7.2 & 24.3 & 24.7
& 4.5 & \textbf{7.8} & 34.5 & 52.0 & 20.9 & 21.7
& 11.5 & 4.2 \\

\midrule

RCGOcc-S (Ours)
& C+R
& \underline{35.1}
& \underline{23.0}
& \underline{31.1}
& \underline{8.8}
& \underline{26.3}
& \underline{27.6}
& \underline{4.9}
& 5.1
& \underline{41.0}
& \underline{51.3}
& \underline{22.2}
& \underline{23.8}
& 11.6
& \textbf{8.5} \\

RCGOcc (Ours)$^{\dagger}$
& C+R
& \textbf{38.4}
& \textbf{25.8}
& \textbf{33.6}
& \textbf{9.8}
& \textbf{28.9}
& \textbf{29.0}
& \textbf{8.1}
& \underline{6.9}
& \textbf{43.3}
& \textbf{55.0}
& \textbf{25.7}
& \textbf{27.8}
& \textbf{15.3}
& 7.4 \\

\bottomrule
\end{tabular}
}

\caption{3D semantic occupancy prediction on the OmniHD-Scenes test set.
All methods use ResNet-50 at $544\times960$ resolution.
Mod. denotes the input modality, where C is camera and C+R is camera with 4D radar.
$^{\dagger}$ denotes methods using multi-frame input, and ``-S'' denotes single-frame variants.
$^{\ast}$ marks our reproductions with official code.}
\label{tab:omnihd_occ}
\end{table*}

The rendered occupancy map defines the occupied voxel set as
\begin{equation}
\mathcal{X}_{\mathrm{occ}}^{(l)}
=
\left\{
\mathbf{x}
\mid
o^{(l)}(\mathbf{x})>\tau_o
\right\}.
\end{equation}
For each $\mathbf{x}\in\mathcal{X}_{\mathrm{occ}}^{(l)}$, the voxel feature $\mathbf{V}^{(l)}(\mathbf{x})$ is rendered from the active Gaussian set $\mathcal{A}^{(l)}(\mathbf{x})$ defined in SGS.
Before the next decoder layer, we prune Gaussians that are inactive at all occupied voxels.

For multi-scale aggregation, the layer-wise features
$\{\mathbf{V}^{(l)}\}_{l=1}^{L}$
are projected onto the finest grid and fused using sparse 3D convolutions over the union of active locations.
This sparse fusion integrates complementary cues across scales, and a lightweight head decodes the fused features into per-voxel occupancy and semantic predictions.

\subsection{Group-wise Temporal Merging}
\label{sec:gtm}
Temporal occupancy fusion requires preserving scene context while accounting for object motion. As illustrated in Fig.~\ref{fig:method}(b), GTM aligns past Gaussians to the current frame and merges redundant observations within each object-scale group, yielding a compact Gaussian set for temporal cross-attention at each decoder layer.

\noindent\textbf{Group-wise Merging.}
At the final decoder layer, the scale-group head is applied once more without further splitting.
The resulting group labels are stored with the Gaussian set in a first-in, first-out (FIFO) queue containing the most recent $N_f$ frames.
Past Gaussians are aligned to the current frame using ego motion and their predicted velocities.
Velocity prediction is supervised using voxel-wise labels derived from 3D box annotations, with each label assigned to the Gaussian that contributes most to its corresponding voxel.

The aligned Gaussian means are voxelized separately for each group, and the Gaussian with the highest opacity in each voxel is selected as the representative $G_r$.
For each remaining Gaussian $G_j$ in the same voxel, we compute its affinity with $G_r$ as
\begin{equation}
A_{jr}
=
\tfrac{1}{2}
\left(
s_{jr}^{f}
+
s_{jr}^{g}
\right),
\end{equation}
where $s_{jr}^{f}=\max(0,\cos(\mathbf{f}_j,\mathbf{f}_r))$ is the clipped feature similarity and
$s_{jr}^{g}=\exp(-D_B(G_j,G_r))$ is the Bhattacharyya coefficient~\cite{bhattacharyya} for spatial overlap.
For each $G_r$, we form the merge set
$\mathcal{M}=\{G_r\}\cup\{G_j\mid A_{jr}>\tau_m\}$
and update $G_r$ by merging all Gaussians in $\mathcal{M}$.

We compute normalized opacity weights over $\mathcal{M}$ as
$w_j=\sigma(\alpha_j)/\sum_{k\in\mathcal{M}}\sigma(\alpha_k)$.
The representative mean, feature, and velocity are computed as weighted averages over $\mathcal{M}$.
To preserve the spatial distribution after merging, we compute the representative covariance as
\begin{equation}
\bar{\boldsymbol{\Sigma}}
=
\sum_{j\in\mathcal{M}}
w_j
\left(
\boldsymbol{\Sigma}_j
+
\mathbf{d}_j\mathbf{d}_j^{\top}
\right),
\qquad
\mathbf{d}_j
=
\boldsymbol{\mu}_j-\bar{\boldsymbol{\mu}}.
\end{equation}
We decompose $\bar{\boldsymbol{\Sigma}}$ to obtain the representative scale and rotation.
The representative opacity logit is updated as
$\bar{\alpha}
=
\operatorname{logit}
\left(
1-\prod_{j\in\mathcal{M}}
\bigl(1-\sigma(\alpha_j)\bigr)
\right)$.
Through group-wise merging, GTM combines redundant Gaussians across frames into a compact, motion-aligned set while preserving scene context.

\noindent\textbf{Reconstruction-Guided Refinement.}
We improve consistency between the merged Gaussian set and current observations through an auxiliary reconstruction objective supervised by semantic occupancy labels.
A lightweight module refines the merged Gaussians using sparse convolution and residual updates to the Gaussian parameters.
The refined Gaussians are splatted onto the voxel grid and decoded into current-frame occupancy and semantic predictions.
The reconstruction head is used only during training, while the refined Gaussians serve as keys and values for temporal cross-attention at each decoder layer.

\subsection{Training Objectives}
\label{sec:loss}
RCGOcc is trained with the occupancy loss and auxiliary losses for Gaussian splatting, scale grouping, velocity prediction, and temporal reconstruction as 
\begin{equation}
\begin{aligned}
\mathcal{L}
={}&
\mathcal{L}_{\mathrm{occ}}
+\sum_{l=1}^{L}
\left(
\lambda_{s}\mathcal{L}_{\mathrm{splat}}^{(l)}
+\lambda_{g}\mathcal{L}_{\mathrm{scale}}^{(l)}
\right) \\
&+
\lambda_{v}\mathcal{L}_{\mathrm{vel}}
+\lambda_{r}\mathcal{L}_{\mathrm{recon}}.
\end{aligned}
\label{eq:loss_total}
\end{equation}
Here, $\mathcal{L}_{\mathrm{occ}}$ combines focal, cross-entropy, and Lov\'asz losses for final occupancy prediction.
At each decoder layer, $\mathcal{L}_{\mathrm{splat}}^{(l)}$ is a binary cross-entropy loss on rendered occupancy, while $\mathcal{L}_{\mathrm{scale}}^{(l)}$ is a three-way cross-entropy loss over small foreground, large foreground, and background.
The scale-group labels are derived from a dataset-specific semantic mapping (e.g., pedestrians and cycles as small foreground, cars and large vehicles as large foreground, and vegetation as background).
$\mathcal{L}_{\mathrm{vel}}$ uses Smooth L1 loss to supervise final-layer velocities, and $\mathcal{L}_{\mathrm{recon}}$ combines auxiliary splatting and semantic occupancy losses.
Detailed loss formulations, weights, and complete dataset-specific semantic mappings are provided in the supplementary material.

% Preamble
% \usepackage{booktabs}
% \usepackage{amssymb} % for \checkmark

\begin{table}[t]
\centering

{\small
\setlength{\tabcolsep}{3mm}

\begin{tabular}{c|ccc|cc}
\toprule
Baseline & SGS & MSS & GTM & SC IoU & mIoU \\
\midrule
$\checkmark$ &              &              &              & 33.1 & 20.6 \\
$\checkmark$ & $\checkmark$ &              &              & 34.1 & 22.5 \\
$\checkmark$ & $\checkmark$ & $\checkmark$ &              & 34.9 & 23.1 \\
$\checkmark$ & $\checkmark$ & $\checkmark$ & $\checkmark$ & \textbf{37.3} & \textbf{25.0} \\
\bottomrule
\end{tabular}
}

\caption{Ablation study of the main components.}
\label{tab:abl_component}
\end{table}

\section{Experiments}
\label{sec:experiments}
\subsection{Experimental Setup.}
\paragraph{Datasets and Metrics.}
OmniHD-Scenes contains six surround-view cameras, six 4D imaging radars, and 11-class occupancy labels on a $240\times160\times16$ grid at $0.5$\,m resolution.
Occ3D-nuScenes provides 17-class occupancy from six cameras and five conventional radars on a $200\times200\times16$ grid at $0.4$\,m resolution.
Following the official splits, we report SC IoU/mIoU on OmniHD-Scenes and IoU/mIoU on Occ3D-nuScenes.
Additional dataset and evaluation details are included in the supplementary material.

\noindent\textbf{Implementation Details.}
We use a four-layer decoder with 9,600 learnable Gaussians and modality-specific deformable attention with nine heads and one sampling point per head.
Following ViewFormer~\cite{viewformer}, we retain the final-layer Gaussian sets from the previous eight frames.
Across decoder layers, we use voxel sizes $[4,2,1,1]$ m, with $K_l=[2,3,5,5]$ and $K_s=[2,4,6,6]$.
We set $\tau_a=\tau_o=\tau_m=0.3$.
We train RCGOcc for 24 epochs on OmniHD-Scenes and 36 epochs on Occ3D-nuScenes, while ablation models on OmniHD-Scenes are trained for 16 epochs.
We measure inference latency on a single RTX 4090 GPU. Detailed training configurations and hyperparameters are provided in the supplementary material.

\subsection{Comparison with State-of-the-Art Methods}
Table~\ref{tab:omnihd_occ} compares RCGOcc with camera-only and radar-camera methods on OmniHD-Scenes.
RCGOcc achieves $38.4$ SC~IoU and $25.8$ mIoU, outperforming Doracamom, the previous best radar-camera method, by $+4.4$ SC~IoU and $+4.0$ mIoU.
Its single-frame variant, RCGOcc-S, also surpasses Doracamom-S by $+3.6$ SC~IoU and $+3.5$ mIoU while running at $8.5$ FPS.
The improvements are particularly notable for small objects, including pedestrians, riders, and cyclists, while RCGOcc runs at $7.4$ FPS.

\subsection{Ablation Studies and Analysis}
\paragraph{Component analysis.}
Table~\ref{tab:abl_component} evaluates the incremental contribution of each component.
Our baseline extends ViewFormer~\cite{viewformer} with a radar branch that incorporates radar voxel features through an additional deformable cross-attention module, without temporal fusion.
SGS improves mIoU by $+1.9$ through Gaussian allocation according to scene-element scale, while MSS adds $+0.6$ through coarse-to-fine splatting and multi-scale feature aggregation.
GTM further contributes $+1.9$ mIoU by aligning and merging past Gaussians into a compact set.
Together, the three modules improve the baseline by $+4.4$ mIoU, confirming their complementary benefits.

% Preamble
% \usepackage{booktabs}

\begin{table}[t]
\centering

{\small
\setlength{\tabcolsep}{1mm}

\begin{tabular}{@{}lrrrrrrr@{}}
\toprule
Strategy
& \shortstack{Avg. \#\\Gauss.$\downarrow$}
& \shortstack{SC\\IoU$\uparrow$}
& mIoU$\uparrow$
& Ped.
& Rider
& Cyc.
& \shortstack{Lat.\\(ms)$\downarrow$} \\
\midrule

No split
& 9{,}600
& 33.1
& 20.6
& 3.5
& 21.6
& 4.2
& \textbf{104.4} \\

Non-empty
& 17{,}532
& 33.6
& 21.7
& 5.8
& 23.1
& 4.7
& 125.1 \\

FG-only
& 15{,}772
& 33.9
& 22.2
& 6.8
& 23.7
& 4.6
& 116.8 \\

\midrule

\textbf{SGS (Ours)}
& 13{,}510
& \textbf{34.1}
& \textbf{22.5}
& \textbf{7.3}
& \textbf{24.1}
& \textbf{4.8}
& 114.0 \\

\bottomrule
\end{tabular}
}

\caption{Ablation study of splitting strategies in SGS.
The number of Gaussians is measured at the final stage and averaged
across all evaluation samples.}
\label{tab:abl_split}
\end{table}
% Preamble
% \usepackage{booktabs}
% \usepackage{amssymb} % for \checkmark
\begin{table}[t]
\centering

{\small
\setlength{\tabcolsep}{13.5pt}

\begin{tabular}{lccc}
\toprule
Voxel sizes (m)
& FPN
& SC IoU$\uparrow$
& mIoU$\uparrow$ \\
\midrule

$[1,1,1,1]$
& --
& 34.1
& 22.5 \\

$[4,2,1,1]$
& --
& 34.4
& 22.7 \\

$[1,1,1,1]$
& $\checkmark$
& 34.5
& 22.8 \\

\midrule

$[4,2,1,1]$
& $\checkmark$
& \textbf{34.9}
& \textbf{23.1} \\

\bottomrule
\end{tabular}
}

\caption{Ablation study of voxel sizes and FPN in MSS.
The listed voxel sizes are used for splatting at each decoder layer.}
\label{tab:abl_mss}
\end{table}

\paragraph{Ablation Study of SGS.}
Table~\ref{tab:abl_split} compares different splitting strategies in SGS.
Splitting all non-empty regions improves mIoU by $+1.1$ but nearly doubles the Gaussian count and increases latency from $104.4$ to $125.1$\,ms.
Restricting splitting to foreground regions yields a further $+0.5$ mIoU and reduces latency by $8.3$\,ms.
Compared with foreground-only splitting, SGS improves mIoU by $+0.3$ while using $14.3\%$ fewer Gaussians and reducing latency by $2.8$\,ms, with consistent gains on small-object classes.

\begin{figure*}[t]
    \centering
    \includegraphics[width=0.88\textwidth]{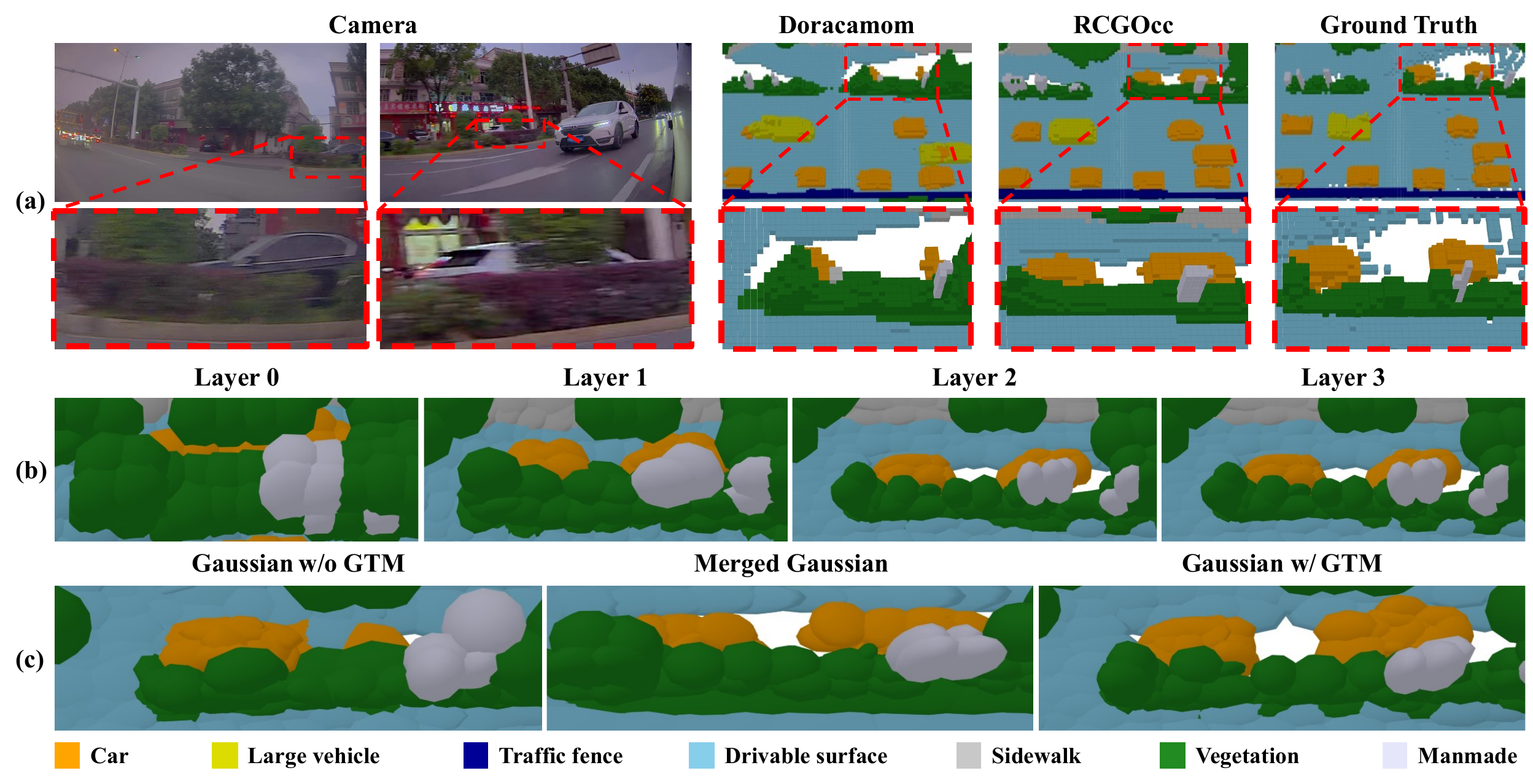}
    \caption{Qualitative analysis on the OmniHD-Scenes test set.
    Red dashed boxes mark partially occluded regions.
    (a) Comparison with Doracamom, showing more accurate predictions in partially occluded regions.
    (b) Layer-wise Gaussian evolution under SGS and MSS, illustrating coarse-to-fine refinement.
    (c) Effect of GTM, where temporal merging preserves scene elements missing from the current-frame Gaussian set.}
\label{fig:qual}
\end{figure*}

% Preamble
% \usepackage{booktabs}
% \usepackage{amssymb} % for \checkmark
%

\begin{table}[t]
\centering

{\small
\setlength{\tabcolsep}{1mm}

\begin{tabular*}{\columnwidth}
{@{\extracolsep{\fill}}lccccc@{}}
\toprule
Merge strategy
& $\mathcal{L}_{\mathrm{recon}}$
& \shortstack{SC\\IoU$\uparrow$}
& mIoU$\uparrow$
& \shortstack{Avg. \#\\Gauss.$\downarrow$}
& \shortstack{Lat.\\(ms)$\downarrow$} \\
\midrule

No merge
& --
& \underline{36.7}
& \underline{24.7}
& 36{,}879
& 150.5 \\

No merge + Top-$k$
& --
& 35.9
& 23.9
& \textbf{1{,}840}
& \textbf{127.2} \\

Group-agnostic
& --
& 36.1
& 24.2
& 9{,}609
& 136.4 \\

\midrule

\multirow{2}{*}{\textbf{Group-wise (Ours)}}
& --
& 36.3
& 24.7
& 7{,}757
& 133.5 \\

& $\checkmark$
& \textbf{37.3}
& \textbf{25.0}
& \underline{7{,}514}
& \underline{133.4} \\

\bottomrule
\end{tabular*}
}

\caption{Ablation study of GTM merging strategies and reconstruction loss.
The Gaussian count is averaged over evaluation samples after merging.}
\label{tab:abl_merge}
\end{table}
% Preamble
% \usepackage{booktabs}
% \usepackage{amssymb} % for \checkmark

\begin{table}[t]
\centering

{\small
\setlength{\tabcolsep}{20pt}

\begin{tabular}{ccc}
\toprule
\shortstack{Gaussian motion\\compensation}
& SC IoU$\uparrow$
& mIoU$\uparrow$ \\
\midrule

--
& 34.9
& 23.2 \\

$\checkmark$
& \textbf{37.3}
& \textbf{25.0} \\

\bottomrule
\end{tabular}
}

\caption{Effect of Gaussian motion compensation.}
\label{tab:motion_compensation}
\end{table}
% Preamble
% \usepackage{booktabs}

\begin{table}[t]
\centering

{\small
\setlength{\tabcolsep}{1mm}

\begin{tabular*}{\columnwidth}
{@{\extracolsep{\fill}}lccc@{}}
\toprule
Method
& Mod.
& SC IoU$\uparrow$
& mIoU$\uparrow$ \\
\midrule

PanoOcc$^{\dagger}$~\cite{panoocc}
& C
& 24.0
& 14.0 \\

BEVFormer-T$^{\dagger}$~\cite{bevformer}
& C
& 27.1
& 14.9 \\

% \midrule

M-CONet~\cite{openoccupancy}
& C+R
& 26.7
& 15.3 \\

Doracamom$^{\dagger}$~\cite{doracamom}
& C+R
& 31.1
& 20.3 \\

MetaOcc$^{\dagger}$~\cite{metaocc}
& C+R
& 31.4
& 20.6 \\

\midrule

\textbf{RCGOcc (Ours)$^{\dagger}$}
& C+R
& \textbf{35.7}
& \textbf{24.1} \\

\bottomrule
\end{tabular*}
}

\caption{3D semantic occupancy under nighttime and rainy conditions
on the OmniHD-Scenes test set.
$^{\dagger}$ denotes methods using multi-frame input.}
\label{tab:adverse}
\end{table}

\paragraph{Ablation Study of MSS.}
Table~\ref{tab:abl_mss} analyzes the coarse-to-fine voxel design and multi-scale feature aggregation in MSS.
Using the coarse-to-fine voxel sizes improves mIoU by $+0.2$ without FPN and by $+0.3$ with FPN.
Adding FPN further improves mIoU by $+0.3$ and $+0.4$ under the uniform and coarse-to-fine settings, respectively.
These results show that progressively finer splatting and sparse fusion of layer-wise features complement each other in occupancy prediction.

\paragraph{Ablation Study of GTM.}
Table~\ref{tab:abl_merge} evaluates the merging strategies and reconstruction loss in GTM.
Compared with no merging, group-wise merging reduces the Gaussian count by $79.0\%$ at comparable mIoU and outperforms group-agnostic merging by $+0.5$ mIoU.
Following S2GO~\cite{s2go}, Top-$k$ selects the 256 highest-opacity Gaussians but achieves an mIoU $0.8$ lower than group-wise merging.
The reconstruction loss further improves SC~IoU by $+1.0$ and mIoU by $+0.3$ without inference overhead.
Table~\ref{tab:motion_compensation} shows that velocity-based motion compensation improves mIoU by $+1.8$, demonstrating the importance of aligning moving objects before temporal merging.

% Preamble
% \usepackage{booktabs}

\begin{table}[t]
\centering

{\small
\begin{tabular*}{\columnwidth}
{@{\extracolsep{\fill}}lccc@{}}
\toprule
Method
& Mod.
& mIoU$\uparrow$
& IoU$\uparrow$ \\
\midrule

ViewFormer$^{\dagger}$~\cite{viewformer}
& C
& 41.9
& 70.0 \\

OctreeOcc$^{\dagger,\S}$~\cite{octreeocc}
& C
& 44.0
& -- \\

COTR$^{\dagger}$~\cite{cotr}
& C
& 44.5
& 75.0 \\

ALOcc$^{\dagger}$~\cite{alocc}
& C
& 45.5
& -- \\

TEOcc$^{\dagger}$~\cite{teocc}
& C+R
& 42.9
& -- \\

HyDRa$^{\dagger}$~\cite{hydra}
& C+R
& 44.4
& -- \\

REOcc$^{\dagger}$~\cite{reocc}
& C+R
& 45.3
& -- \\

\midrule

\textbf{RCGOcc (Ours)$^{\dagger}$}
& C+R
& \textbf{47.0}
& \textbf{76.5} \\

\bottomrule
\end{tabular*}
}

\caption{3D semantic occupancy prediction on Occ3D-nuScenes.
Unless otherwise noted, all methods use ResNet-50 at $256\times704$;
$^{\dagger}$ denotes methods using multi-frame input, and $^{\S}$ denotes
ResNet-101-DCN at $900\times1600$.}
\label{tab:nusc_occ}
\end{table}

\paragraph{Robustness under Adverse Conditions.}
Table~\ref{tab:adverse} evaluates the robustness of RCGOcc under nighttime and rainy conditions.
RCGOcc achieves the best performance, outperforming MetaOcc and Doracamom by $+3.5$ and $+3.8$ mIoU, respectively.

\paragraph{Generalization to Conventional Radar.}
Table~\ref{tab:nusc_occ} evaluates RCGOcc on Occ3D-nuScenes with conventional radar.
Despite the lower point density and absence of elevation measurements, RCGOcc outperforms ALOcc and REOcc by $+1.5$ and $+1.7$ mIoU, respectively, demonstrating that our method generalizes effectively to conventional radar.

% \paragraph{Qualitative Results.}
% Fig.~\ref{fig:qual} presents qualitative predictions and intermediate Gaussian sets on OmniHD-Scenes.
% RCGOcc more accurately predicts vehicles in partially occluded regions than Doracamom, as shown in Fig.~\ref{fig:qual}(a).
% Layer-wise Gaussian sets in Fig.~\ref{fig:qual}(b) illustrate how SGS and MSS progressively split and refine Gaussians to separate adjacent objects and capture finer structures.
% Finally, Fig.~\ref{fig:qual}(c) shows how GTM complements incomplete current-frame Gaussians with the merged set from past observations, enabling accurate prediction of the occluded vehicle.
% Additional qualitative comparisons are provided in the supplementary material.
\paragraph{Qualitative Results.}
Fig.~\ref{fig:qual} presents qualitative predictions and intermediate Gaussian sets on OmniHD-Scenes.
RCGOcc more accurately predicts vehicles in partially occluded regions than Doracamom, as shown in Fig.~\ref{fig:qual}(a).
Layer-wise Gaussian sets in Fig.~\ref{fig:qual}(b) illustrate how SGS and MSS progressively split and refine Gaussians to separate adjacent objects and capture finer structures.
Finally, Fig.~\ref{fig:qual}(c) shows how GTM complements incomplete current-frame Gaussians with merged past Gaussians, enabling accurate prediction of the occluded vehicle.
Additional qualitative comparisons are provided in the supplementary material.

\section{Conclusion}
\label{sec:conclusion}
We presented RCGOcc, a Gaussian-based radar-camera framework that adapts spatial capacity to object scale and integrates motion-aligned observations across frames.
SGS groups occupied voxels by object scale and allocates Gaussians accordingly, while MSS iteratively applies SGS across voxel scales and fuses the resulting features to progressively resolve scene structures.
GTM aligns past Gaussians, merges redundant observations within each object-scale group into a compact set, and refines the merged set through current-frame occupancy reconstruction.
On OmniHD-Scenes, RCGOcc outperforms the previous best radar-camera method by $\mathbf{+4.4}$ SC~IoU and $\mathbf{+4.0}$ mIoU.
Results on Occ3D-nuScenes further demonstrate its generalization to conventional radar.

\section*{Acknowledgments}
This work was supported by 1) the Institute of Information \& Communications Technology Planning \& Evaluation (IITP) grant funded by the Korea government (MSIT) [No. RS-2021-II211343, Artificial Intelligence Graduate School Program (Seoul National University)], and 2) the Ministry of Trade, Industry and Energy (MOTIE, Korea) (No. RS-2024-00443216, Development and PoC of On-Device AI Computing based AI Fusion Mobility Device).

\bibliography{aaai2027}

\clearpage
\section*{Supplementary Materials}

\setcounter{section}{0}
\setcounter{subsection}{0}
\setcounter{figure}{0}
\setcounter{table}{0}
\setcounter{equation}{0}
\setcounter{secnumdepth}{2}
\setlength{\dblfloatsep}{8pt plus 2pt minus 2pt}
\renewcommand{\thesection}{S\arabic{section}}
\renewcommand{\thesubsection}{\thesection.\arabic{subsection}}
\renewcommand{\thefigure}{S\arabic{figure}}
\renewcommand{\thetable}{S\arabic{table}}
\renewcommand{\theequation}{S\arabic{equation}}

This supplementary material provides implementation details, additional analyses, and qualitative results for RCGOcc.
Sections~\ref{sec:datasets_metrics} and~\ref{sec:implementation} describe the datasets, evaluation metrics, network configuration, training objectives, and dataset-specific scale-group mappings.
Sections~\ref{sec:gaussian_encoder} and~\ref{sec:supp_mss} provide further details on the Gaussian Encoder and Multi-Scale Splatting (MSS), respectively.
Sections~\ref{sec:additional_experiments} and~\ref{sec:qualitative} present additional experiments and qualitative results.

\section{Datasets and Evaluation Metrics}
\label{sec:datasets_metrics}

\paragraph{Datasets.}
We evaluate RCGOcc on OmniHD-Scenes~\cite{omnihd} and Occ3D-nuScenes~\cite{occ3d}.
OmniHD-Scenes comprises 200 annotated clips containing 11,921 keyframes captured by six surround-view cameras and six 4D imaging radars.
Following MetaOcc~\cite{metaocc} and Doracamom~\cite{doracamom}, we use 8,321 keyframes for training and 3,600 for testing.
The occupancy range spans $[-60\,\mathrm{m},\,60\,\mathrm{m}]$, $[-40\,\mathrm{m},\,40\,\mathrm{m}]$, and $[-3\,\mathrm{m},\,5\,\mathrm{m}]$ along the $X$, $Y$, and $Z$ axes, respectively.
With a voxel size of $0.5\,\mathrm{m}$, this range yields a $240\times160\times16$ grid.

Occ3D-nuScenes consists of 700 training scenes and 150 validation scenes captured by six surround-view cameras and five conventional radars.
Its occupancy range spans $[-40\,\mathrm{m},\,40\,\mathrm{m}]$ along the $X$ and $Y$ axes and $[-1\,\mathrm{m},\,5.4\,\mathrm{m}]$ along the $Z$ axis.
With a voxel size of $0.4\,\mathrm{m}$, this range yields a $200\times200\times16$ grid.

\paragraph{Evaluation Metrics.}
We report scene-completion IoU (SC IoU) and mean IoU (mIoU) on OmniHD-Scenes, and IoU and mIoU on Occ3D-nuScenes.
mIoU averages the per-class IoU over the $C$ non-free semantic classes as 
\begin{equation}
\mathrm{mIoU}
=
\frac{1}{C}
\sum_{c=1}^{C}
\frac{\mathrm{TP}_{c}}
{\mathrm{TP}_{c}+\mathrm{FP}_{c}+\mathrm{FN}_{c}},
\label{eq:supp_miou}
\end{equation}
where $\mathrm{TP}_{c}$, $\mathrm{FP}_{c}$, and $\mathrm{FN}_{c}$ denote the true-positive, false-positive, and false-negative counts for class $c$, respectively.
For Occ3D-nuScenes, both metrics are computed only over voxels marked valid by the provided camera-visibility mask.

\section{Implementation Details}
\label{sec:implementation}
We initialize the image backbone with FCOS3D-pretrained weights~\cite{fcos3d} on OmniHD-Scenes, following MetaOcc~\cite{metaocc} and Doracamom~\cite{doracamom}.
For Occ3D-nuScenes, we follow ViewFormer~\cite{viewformer}, initialize the image backbone with pretrained weights from FB-Occ~\cite{fbocc}, use $10{,}000$ learnable Gaussians, and set the splatting voxel sizes to $[3.2,1.6,0.8,0.8]$\,m.
We voxelize the aligned historical Gaussians at a resolution of $2.0$\,m before group-wise merging in GTM.

We train RCGOcc for 24 epochs on OmniHD-Scenes and 36 epochs on Occ3D-nuScenes; all ablation models on OmniHD-Scenes are trained for 16 epochs.
We use AdamW with a learning rate of $2\times10^{-4}$, a weight decay of $0.01$, and a total batch size of four.
During training, we apply random resizing ($0.386$--$0.55$), cropping, horizontal flipping, photometric distortion, GridMask, and random flips along the $X$ and $Y$ axes in voxel space.

\paragraph{Scale-Group Labels.}
\begin{table}[tb]
  \centering
  \footnotesize
  \setlength{\tabcolsep}{5pt}
  \renewcommand{\arraystretch}{1.15}
  \begin{tabular}{@{}lcp{0.64\columnwidth}@{}}
    \toprule
    Group & \# & Semantic classes \\
    \midrule
    \multicolumn{3}{@{}l}{\textit{OmniHD-Scenes}} \\
    Small FG   & 3 & pedestrian, rider, cycle \\
    Large FG   & 2 & car, large vehicle \\
    Background & 6 & drivable surface, sidewalk, vegetation, manmade,
                     road obstacle, traffic fence \\
    \midrule
    \multicolumn{3}{@{}l}{\textit{Occ3D-nuScenes}} \\
    Small FG   & 3 & bicycle, motorcycle, pedestrian \\
    Large FG   & 5 & bus, car, construction vehicle, trailer, truck \\
    Background & 9 & drivable surface, other flat, terrain, sidewalk,
                     vegetation, manmade, barrier, traffic cone, others \\
    \bottomrule
  \end{tabular}
  \caption{Object Scale-Group Mapping. Foreground classes are partitioned into Small FG and Large FG according to their characteristic physical extent, while the remaining occupied classes form Background. The free label is excluded.}
  \label{tab:scale_group_mapping}
\end{table}
We divide the non-free semantic classes into Small FG, Large FG, and Background, as summarized in Table~\ref{tab:scale_group_mapping}.
Small FG includes compact foreground objects, Large FG includes vehicle-scale objects, and Background comprises the remaining occupied classes.
These labels supervise the scale-group head in SGS, while GTM uses the corresponding predicted groups for group-wise merging.

For each decoder layer, we obtain occupancy and scale-group labels by max-pooling the corresponding masks to the layer-specific splatting resolution.
If a pooled voxel contains multiple scale groups, we assign its label according to the priority
$\text{Small FG}>\text{Large FG}>\text{Background}$.
For Occ3D-nuScenes, the camera-visibility mask is downsampled, and both occupancy and scale-group supervision are restricted to valid voxels.

\paragraph{Training Objectives.}
For the objective in Eq.~(11) of the main paper, we set
$(\lambda_s,\lambda_g,\lambda_v,\lambda_r)=(0.5,5,0.1,0.5)$.
The focal, cross-entropy, and Lovász terms in
$\mathcal{L}_{\mathrm{occ}}$ are weighted by $(3,1,1)$, respectively, with
$\gamma=2$ and $\alpha=0.25$ for the focal loss.

At decoder layer $l$, the splatting loss is computed as
\begin{equation}
\mathcal{L}^{(l)}_{\mathrm{splat}}
=
\frac{1}{|\mathcal{X}_l|}
\sum_{\mathbf{x}\in\mathcal{X}_l}
\operatorname{BCE}
\left(
o^{(l)}(\mathbf{x}),
y^{(l)}(\mathbf{x})
\right),
\end{equation}
where $o^{(l)}(\mathbf{x})$ is the rendered class-agnostic occupancy probability,
$y^{(l)}(\mathbf{x})$ is the corresponding binary occupancy label, and
$\mathcal{X}_l$ denotes the valid voxels at layer $l$.

The reconstruction loss is defined as
$\mathcal{L}_{\mathrm{recon}}
=
\mathcal{L}^{\mathrm{mem}}_{\mathrm{splat}}
+
\mathcal{L}^{\mathrm{mem}}_{\mathrm{occ}}$.
Here, $\mathcal{L}^{\mathrm{mem}}_{\mathrm{splat}}$ follows the same binary occupancy supervision as
$\mathcal{L}^{(l)}_{\mathrm{splat}}$, while
$\mathcal{L}^{\mathrm{mem}}_{\mathrm{occ}}$ uses the same formulation and weights as
$\mathcal{L}_{\mathrm{occ}}$.

\section{Details of the Gaussian Encoder}
\label{sec:gaussian_encoder}
\begin{figure}[t]
    \centering
    \includegraphics[width=0.85\columnwidth]{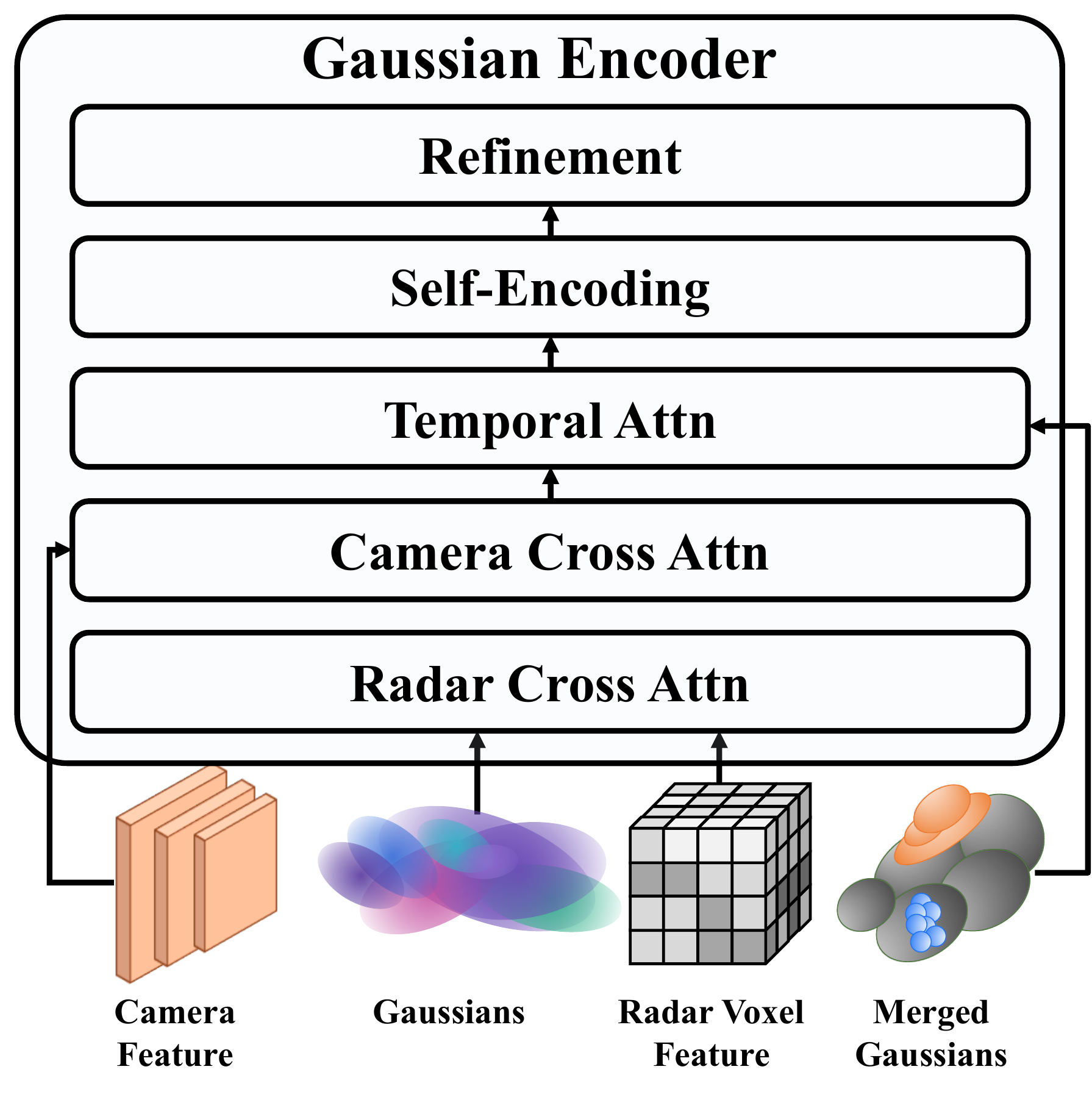}  % S1
    \caption{Gaussian Encoder block used at each decoder layer of RCGOcc.}
\label{fig:gaussian encoder}
\end{figure}

As shown in Fig.~\ref{fig:gaussian encoder}, each Gaussian Encoder sequentially performs radar cross-attention, camera cross-attention, temporal cross-attention, self-encoding, and Gaussian refinement.
The refined Gaussians are then splatted onto the layer-specific voxel grid and passed to SGS, progressively refining the Gaussian representation across decoder layers.

For modality cross-attention, each Gaussian predicts sampling offsets for radar and camera features.
Radar features are sampled by trilinear interpolation on the radar voxel grid, whereas camera features are sampled from the FPN levels in valid camera views and averaged across views.
Temporal cross-attention uses the current-frame Gaussian features as queries and the refined merged Gaussians from GTM as keys and values.
During self-encoding and refinement, the Gaussian means are quantized onto a voxel grid, where a 3D submanifold sparse convolution locally aggregates the Gaussian features.
Finally, the Gaussians are updated with the locally aggregated features, and an MLP refines their means and predicts their scales, rotations, opacity logits, and velocities.

\section{Details of Multi-Scale Splatting (MSS)}
\label{sec:supp_mss}
\begin{figure}[t]
    \centering
    \includegraphics[width=\columnwidth]{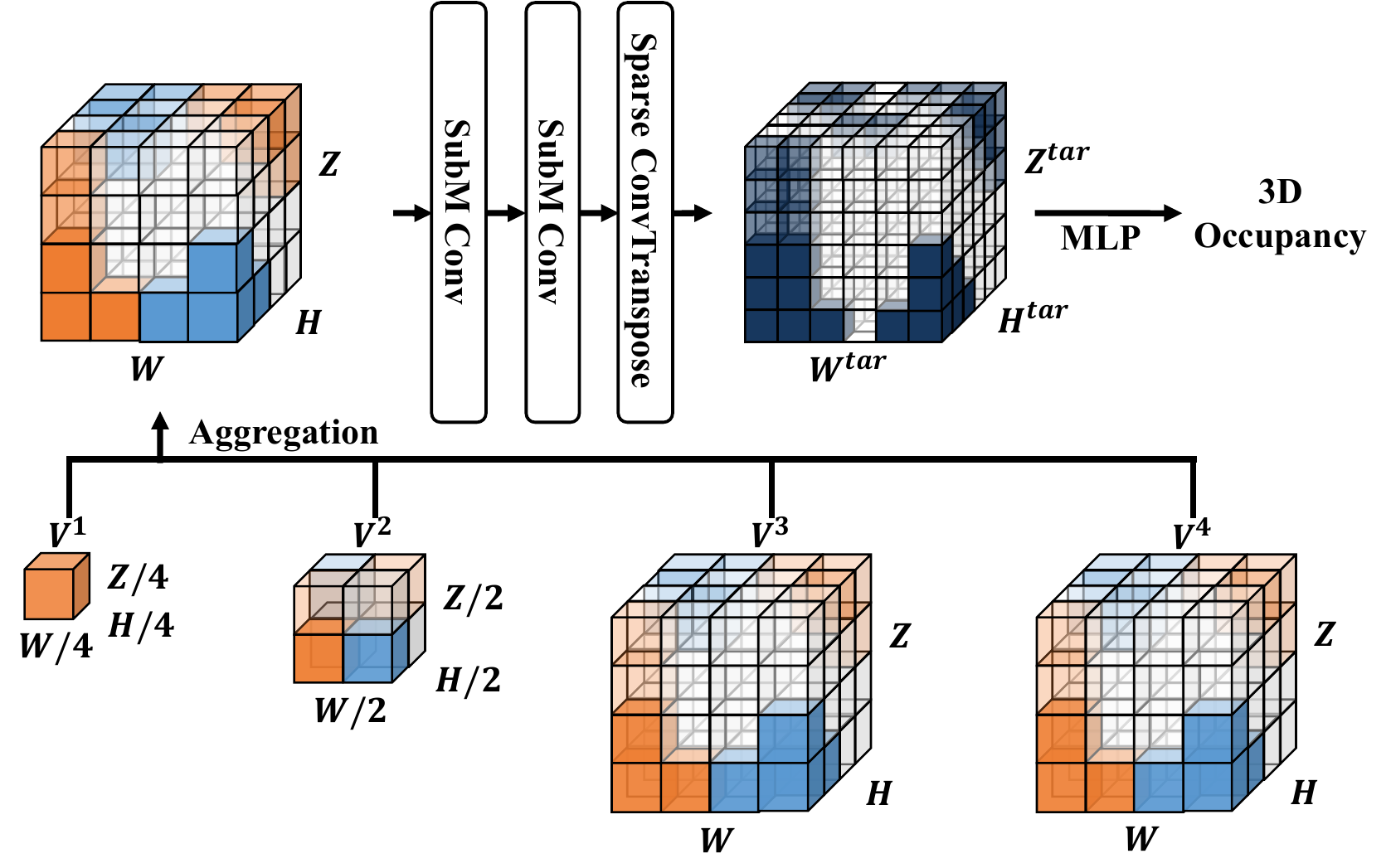}   
    \caption{Multi-scale aggregation and decoding in MSS. Layer-wise splatted
  features are aligned to the finest splatting grid, fused, and upsampled to
  the occupancy resolution.}
\label{fig:mss}
\end{figure}

As illustrated in Fig.~\ref{fig:mss}, MSS aggregates the sparse voxel features produced across decoder layers.
Following VoxelNeXt~\cite{voxelnext}, we align each $\mathbf{V}^{(l)}$ to the finest splatting grid.
Features mapped to the same location are summed, and the union of their voxel coordinates forms the fused representation.
This preserves coarse-scale features after the corresponding Gaussians are pruned in subsequent decoder layers.
The fused representation is processed by two submanifold sparse convolutions and then upsampled by a stride-two sparse transposed convolution.
Finally, an MLP predicts class-agnostic occupancy and semantic logits over $C$ classes.

\section{Additional Experiments}
\label{sec:additional_experiments}
This section presents additional ablation studies of the spatial and temporal components of RCGOcc and reports class-wise comparisons with existing methods on Occ3D-nuScenes.

\paragraph{Ablation Study of Gaussian Split Configurations.}
\begin{table}[tb]
\centering
\small
\setlength{\tabcolsep}{3.2pt}
\renewcommand{\arraystretch}{1.05}
\begin{tabular}{@{}cc|cc@{}}
\toprule
$K_l$ &
$K_s$ &
SC IoU $\uparrow$ &
mIoU $\uparrow$ \\
\midrule
$[4,4,4,4]$ &
$[4,4,4,4]$ &
34.7 & 22.7 \\

$[2,3,5,5]$ &
$[2,3,5,5]$ &
34.5 & 22.8 \\

$[2,4,6,6]$ &
$[2,4,6,6]$ &
34.7 & 22.9 \\

$[2,4,6,6]$ &
$[2,3,5,5]$ &
34.6 & 22.8 \\
\midrule
$\mathbf{[2,3,5,5]}$ &
$\mathbf{[2,4,6,6]}$ &
\textbf{34.9} & \textbf{23.1} \\
\bottomrule
\end{tabular}
\caption{
Ablation study of foreground Gaussian splitting configurations on the OmniHD-Scenes test set.
All variants are evaluated with SGS and MSS, while GTM is disabled.}
\label{tab:split_schedule}
\end{table}
Table~\ref{tab:split_schedule} evaluates different layer-wise split configurations for foreground Gaussians.
Increasing the number of child Gaussians in later decoder layers improves mIoU by up to $0.2$ over the fixed configuration.
Among the evaluated settings, $K_l=[2,3,5,5]$ and $K_s=[2,4,6,6]$ achieves the best performance, reaching $34.9$ SC~IoU and $23.1$ mIoU.
This configuration improves mIoU by $0.4$ over the fixed configuration and by $0.3$ over the setting that assigns more child Gaussians to Large FG.
These results demonstrate the effectiveness of progressively increasing the number of child Gaussians and assigning more children to Small FG.

\paragraph{Ablation Study of the Gaussian Pruning Threshold $\tau_o$.}
\begin{table}[tb]
  \centering
  \small
  \begin{tabular}{c|cc}
    \toprule
    $\tau_o$ & SC IoU $\uparrow$ & mIoU $\uparrow$ \\
    \midrule
    0.0 &
    35.1 &
    22.4 \\
    
    0.1 &
    35.1 &
    22.7 \\
    
    0.2 &
    35.0 &
    22.9 \\
    
    \textbf{0.3} &
    \textbf{34.9} &
    \textbf{23.1} \\
    
    0.4 &
    34.7 &
    22.9 \\
    
    0.5 &
    34.3 &
    22.5 \\
    \bottomrule
  \end{tabular}
  \caption{Ablation study of $\tau_o$ on the
  OmniHD-Scenes test set.}
  \label{tab:prune_thr}
\end{table}
Table~\ref{tab:prune_thr} evaluates $\tau_o$, which defines the occupied voxel set $\mathcal{X}_{\mathrm{occ}}^{(l)}$ used to prune inactive Gaussians.
Performance remains relatively stable for $\tau_o$ between $0.1$ and $0.4$, with the highest mIoU of $23.1$ obtained at $\tau_o=0.3$.
Compared with $\tau_o=0.3$, increasing $\tau_o$ to $0.5$ reduces both SC~IoU and mIoU by $0.6$.
This degradation suggests that an overly high threshold may prune Gaussians that still provide useful cues for occupancy prediction.

\paragraph{Ablation Study of Temporal Memory Length.}

\begin{table}[tb]
\centering
\small
\begin{tabular}{c|ccc}
\toprule
$N_f$ &
SC IoU $\uparrow$ &
mIoU $\uparrow$ &
Latency (ms) $\downarrow$ \\
\midrule
1 & 36.1 & 23.7 & \textbf{131.0} \\
2 & 36.4 & 24.1 & 131.6 \\
4 & 36.6 & 24.5 & 133.0 \\
\textbf{8} & \textbf{37.3} & \textbf{25.0} & 133.4 \\
\bottomrule
\end{tabular}
\caption{Ablation study of the number of memory frames $N_f$ on the OmniHD-Scenes test set.
}
\label{tab:memory_bank_length}
\end{table}
Table~\ref{tab:memory_bank_length} evaluates the number of frames $N_f$ stored in the temporal memory.
Increasing $N_f$ from $1$ to $8$ improves SC~IoU and mIoU by $1.2$ and $1.3$, respectively, while increasing latency by only $2.4$\,ms.
These results demonstrate that reusing compact Gaussian representations from previous frames improves occupancy prediction with limited latency overhead.

\paragraph{Ablation Study of $\tau_m$ in GTM.}
% Effect of the merge affinity threshold in GTM 
\begin{table}[tb]
\centering
\setlength{\tabcolsep}{4pt}
\renewcommand{\arraystretch}{1.1}
\small
\begin{tabular}{c|cccc}
\toprule
$\tau_m$
& SC IoU $\uparrow$
& mIoU $\uparrow$
& \shortstack{Avg. \#\\Gauss. $\downarrow$}
& \shortstack{Latency\\(ms) $\downarrow$} \\
\midrule
No merging
& 36.7
& 24.7
& 36{,}879
& 150.5 \\
\midrule
0.1
& 36.0
& 24.2
& 4{,}947
& 132.1 \\
0.2
& 36.2
& 24.4
& 5{,}629
& 132.8 \\
\textbf{0.3}
& \textbf{36.3}
& \textbf{24.7}
& \textbf{7{,}757}
& \textbf{133.5} \\
0.4
& 36.3
& 24.7
& 10{,}011
& 136.8 \\
0.5
& 36.4
& 24.7
& 13{,}198
& 140.2 \\
\bottomrule
\end{tabular}

\caption{
Ablation study of $\tau_m$ in GTM on the OmniHD-Scenes test set.
The reconstruction loss is disabled to isolate the effect of group-wise merging.
Avg.\ \# Gauss. denotes the resulting number of Gaussians, averaged over evaluation samples.
}
\label{tab:supp_gtm_thr}
\end{table}
Table~\ref{tab:supp_gtm_thr} evaluates the merge affinity threshold $\tau_m$ in GTM.
At $\tau_m=0.3$, GTM achieves the same mIoU as the variant without merging, while reducing the average number of Gaussians from $36{,}879$ to $7{,}757$ and latency by $17.0$\,ms.
Decreasing $\tau_m$ to $0.1$ leads to more aggressive merging and reduces the average number of Gaussians to $4{,}947$, but decreases SC~IoU and mIoU by $0.3$ and $0.5$, respectively.
In contrast, increasing $\tau_m$ to $0.5$ preserves more Gaussians but provides only a $0.1$ gain in SC~IoU and no improvement in mIoU, while increasing latency by $6.7$\,ms.
These results demonstrate that $\tau_m=0.3$ effectively reduces temporal redundancy without compromising mIoU.

\paragraph{Ablation Study of Radar Attributes.}
\begin{table}[tb]
\centering
\small
\setlength{\tabcolsep}{6pt}
\renewcommand{\arraystretch}{1.05}
\begin{tabular}{c|cc}
\toprule
Radar Attributes &
SC IoU $\uparrow$ &
mIoU $\uparrow$ \\
\midrule
--  &
36.3 &
24.1 \\

\checkmark &
\textbf{37.3} &
\textbf{25.0} \\

\bottomrule
\end{tabular}

\caption{Ablation study of radar-specific attributes on the OmniHD-Scenes test set. The variant without these attributes uses 3D radar locations, whereas the full variant additionally incorporates Doppler velocity, power, and signal-to-noise ratio (SNR).
}
\label{tab:radar_attributes}
\end{table}
Table~\ref{tab:radar_attributes} evaluates the contribution of Doppler velocity, power, and SNR.
Incorporating these attributes improves SC~IoU and mIoU by $1.0$ and $0.9$, respectively.
These results demonstrate that radar-specific measurements complement the geometric cues provided by radar locations.

\providecommand{\rh}[1]{\rotatebox[origin=l]{90}{#1}}
% ===== Table S9: Occ3D-nuScenes class-wise =====
\begin{table*}[t]
\centering
\small
\setlength{\tabcolsep}{0.5mm}
\begin{tabular}{@{}l|c|c|ccccccccccccccccc@{}}
\toprule
Method
& Mod.
& mIoU
& \rh{others}
& \rh{barrier}
& \rh{bicycle}
& \rh{bus}
& \rh{car}
& \rh{const. veh.}
& \rh{motorcycle}
& \rh{pedestrian}
& \rh{traffic cone}
& \rh{trailer}
& \rh{truck}
& \rh{drive. surf.}
& \rh{other flat}
& \rh{sidewalk}
& \rh{terrain}
& \rh{manmade}
& \rh{vegetation} \\
\midrule
OctreeOcc$^{\dagger,\S}$\cite{octreeocc}
& C
& 44.0
& 12.0
& 51.7
& 29.9
& \underline{53.5}
& 56.8
& 30.8
& 33.2
& 30.7
& 30.0
& 37.8
& 43.9
& 83.2
& 44.5
& 55.5
& 58.9
& 49.5
& 46.3 \\
ViewFormer$^{\dagger}$\cite{viewformer}
& C
& 41.9
& 12.9
& 50.1
& 28.0
& 44.6
& 52.9
& 22.4
& 29.6
& 28.0
& 29.3
& 35.2
& 39.4
& \underline{84.7}
& \textbf{49.4}
& 57.4
& 59.6
& 47.4
& 40.6 \\
COTR$^{\dagger}$\cite{cotr}
& C
& 44.5
& \underline{13.3}
& \underline{52.1}
& \underline{32.0}
& 46.0
& 55.6
& \underline{32.6}
& 32.8
& 30.4
& \underline{34.1}
& 37.7
& 41.8
& 84.5
& 46.2
& 57.6
& 60.7
& 52.0
& 46.3 \\
ALOcc$^{\dagger}$\cite{alocc}
& C
& \underline{45.5}
& \textbf{15.3}
& \textbf{52.5}
& 30.8
& 47.2
& 55.9
& \textbf{32.7}
& 33.3
& 32.4
& \textbf{36.2}
& \underline{38.9}
& 43.7
& \textbf{84.9}
& \underline{48.5}
& \textbf{58.8}
& \textbf{61.9}
& 53.5
& 47.3 \\
\midrule
TEOcc$^{\dagger}$\cite{teocc}
& C+R
& 42.9
& 10.8
& 50.3
& 24.3
& 49.0
& 57.3
& 29.4
& 24.4
& 30.1
& 28.5
& 36.5
& 43.0
& 84.0
& 43.1
& 56.0
& 59.3
& \underline{54.2}
& \textbf{49.2} \\
HyDRa$^{\dagger}$\cite{hydra}
& C+R
& 44.4
& --
& --
& --
& 52.3
& 56.3
& --
& \underline{35.9}
& \underline{35.1}
& --
& --
& 44.1
& --
& --
& --
& --
& --
& -- \\
REOcc$^{\dagger}$\cite{reocc}
& C+R
& 45.3
& 13.2
& 51.5
& 31.8
& 52.5
& \underline{58.7}
& 29.6
& 32.8
& 33.0
& 32.0
& \textbf{40.0}
& \underline{44.9}
& 84.6
& 45.7
& \underline{57.7}
& 60.3
& 54.0
& 47.5 \\
\midrule
RCGOcc (Ours)$^{\dagger}$
& C+R
& \textbf{47.0}
& 12.5
& 51.5
& \textbf{35.4}
& \textbf{56.3}
& \textbf{60.6}
& 31.0
& \textbf{41.1}
& \textbf{38.5}
& 32.9
& 38.4
& \textbf{47.7}
& 84.6
& 46.9
& 57.4
& \underline{60.9}
& \textbf{54.7}
& \underline{48.2} \\
\bottomrule
\end{tabular}
\caption{Class-wise 3D semantic occupancy prediction on the Occ3D-nuScenes validation set.
Mod.\ denotes the input modality (C: camera; C+R: camera + radar).
All methods use a ResNet-50 backbone with $256\times704$ input resolution, except $^{\S}$,
which is evaluated with ResNet-101-DCN at $900\times1600$.
$^{\dagger}$ denotes temporal modeling.
``--'' denotes classes not reported in the original paper.}
\label{tab:supp_occ3d_class}
\end{table*}

\paragraph{Class-wise Results on Occ3D-nuScenes.}
Table~\ref{tab:supp_occ3d_class} reports the class-wise IoU on the Occ3D-nuScenes validation set.
RCGOcc achieves the highest IoU for bicycle, bus, car, motorcycle, pedestrian, and truck.
The largest gains are observed for motorcycle, bicycle, and pedestrian, indicating particularly strong improvements for compact movable objects.

% preamble: \usepackage{booktabs}
\begin{table}[!tb]
\centering
\small
\setlength{\tabcolsep}{3.0pt}
\begin{tabular}{l c cccc}
\toprule
Method & Mod. & Sunny & Rainy & Day & Night \\
\midrule
ViewFormer~\cite{viewformer}
    & C   
    & 41.5 
    & 42.7 
    & 42.7 
    & 22.0 \\
    
ALOcc~\cite{alocc}
    & C   
    & 44.9 
    & \textbf{47.1} 
    & 46.4 
    & 24.5 \\
    
TEOcc~\cite{teocc}
    & C+R 
    & 42.5 
    & 42.6 
    & 43.6 
    & 24.7 \\
\midrule

RCGOcc (Ours)
    & C+R 
    & \textbf{46.7} 
    & \textbf{47.1}
    & \textbf{47.7} 
    & \textbf{28.2} \\
\bottomrule
\end{tabular}
\caption{Performance comparison under different weather and lighting conditions on the Occ3D-nuScenes validation set. Results are reported in mIoU.}
\label{tab:occ3d_conditions}
\end{table}
\paragraph{Robustness to diverse weather and lighting conditions on Occ3D-nuScenes.}
Table~\ref{tab:occ3d_conditions} reports condition-wise mIoU on the Occ3D-nuScenes validation set.
RCGOcc achieves the highest mIoU under sunny, daytime, and nighttime conditions and the joint-highest mIoU under rainy conditions.
Compared with TEOcc, RCGOcc improves mIoU by $4.2$, $4.5$, $4.1$, and $3.5$ under sunny, rainy, daytime, and nighttime conditions, respectively.
These results demonstrate the robustness of RCGOcc across varying weather and lighting conditions.

\section{Qualitative Results}
\label{sec:qualitative}

\begin{figure*}[t]
    \centering
    \includegraphics[width=0.85\textwidth]{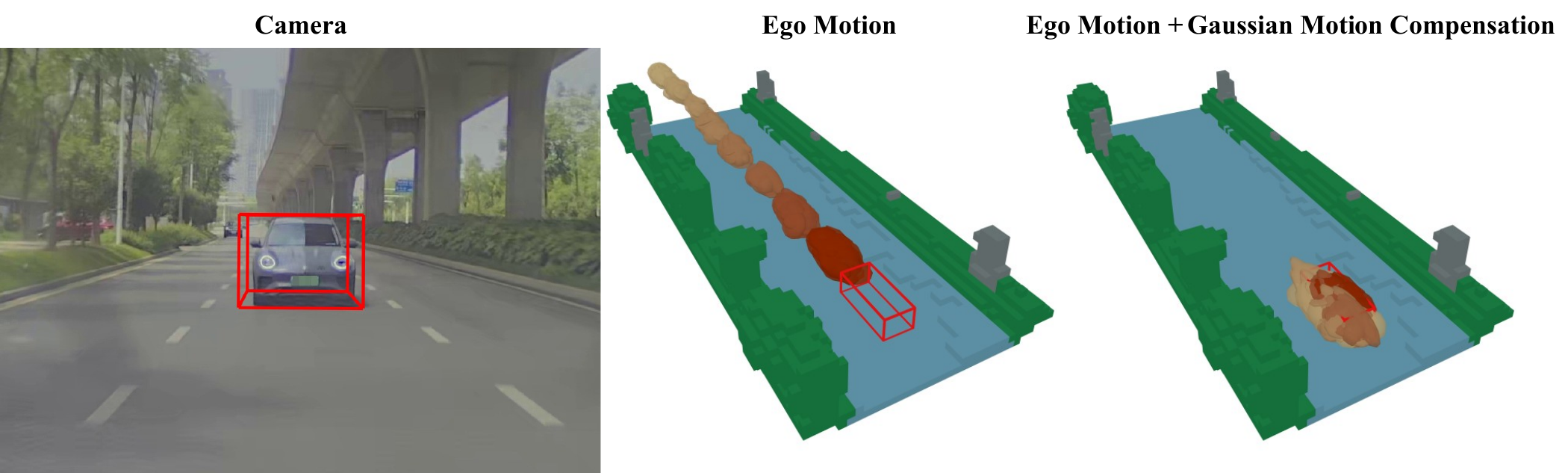}
    \caption{Qualitative comparison of motion compensation in GTM. The red box denotes the ground-truth 3D bounding box in the current frame. 
    Ego-motion compensation leaves historical Gaussians along the past trajectory of the moving vehicle, whereas Gaussian motion compensation shifts them toward the vehicle's current location.}
\label{fig:qual_gaussian_compensate}
\end{figure*}

\paragraph{Effect of Gaussian Motion Compensation.}
Fig.~\ref{fig:qual_gaussian_compensate} visualizes the alignment of historical Gaussians for a moving vehicle.
Ego-motion compensation aligns the static scene but leaves the historical Gaussians along the vehicle's past trajectory.
Applying Gaussian motion compensation shifts the historical Gaussians toward the moving object's current location, yielding better alignment.

\begin{figure*}[!t]
    \centering
    \includegraphics[width=0.85\textwidth]{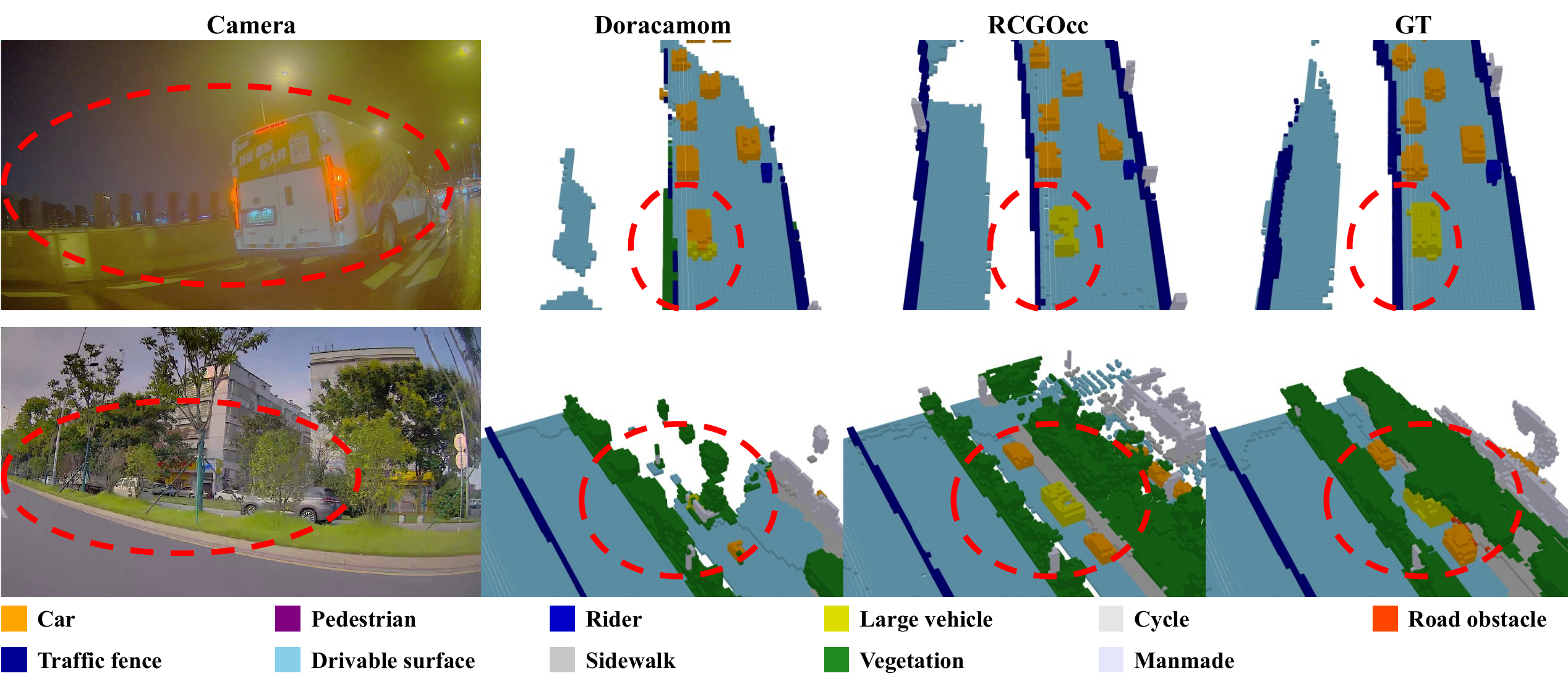}
    \caption{Qualitative analysis on the OmniHD-Scenes test set. Red dashed circles highlight regions where RCGOcc more accurately reconstructs foreground objects.}
\label{fig:qual_omni}
\end{figure*}

\paragraph{Qualitative Results on OmniHD-Scenes.}
Fig.~\ref{fig:qual_omni} presents additional qualitative comparisons with Doracamom on the OmniHD-Scenes test set.
RCGOcc more accurately reconstructs foreground objects in the highlighted regions, whereas Doracamom exhibits missing or fragmented predictions.

\begin{figure*}[!t]
    \centering
    \includegraphics[width=0.85\textwidth]{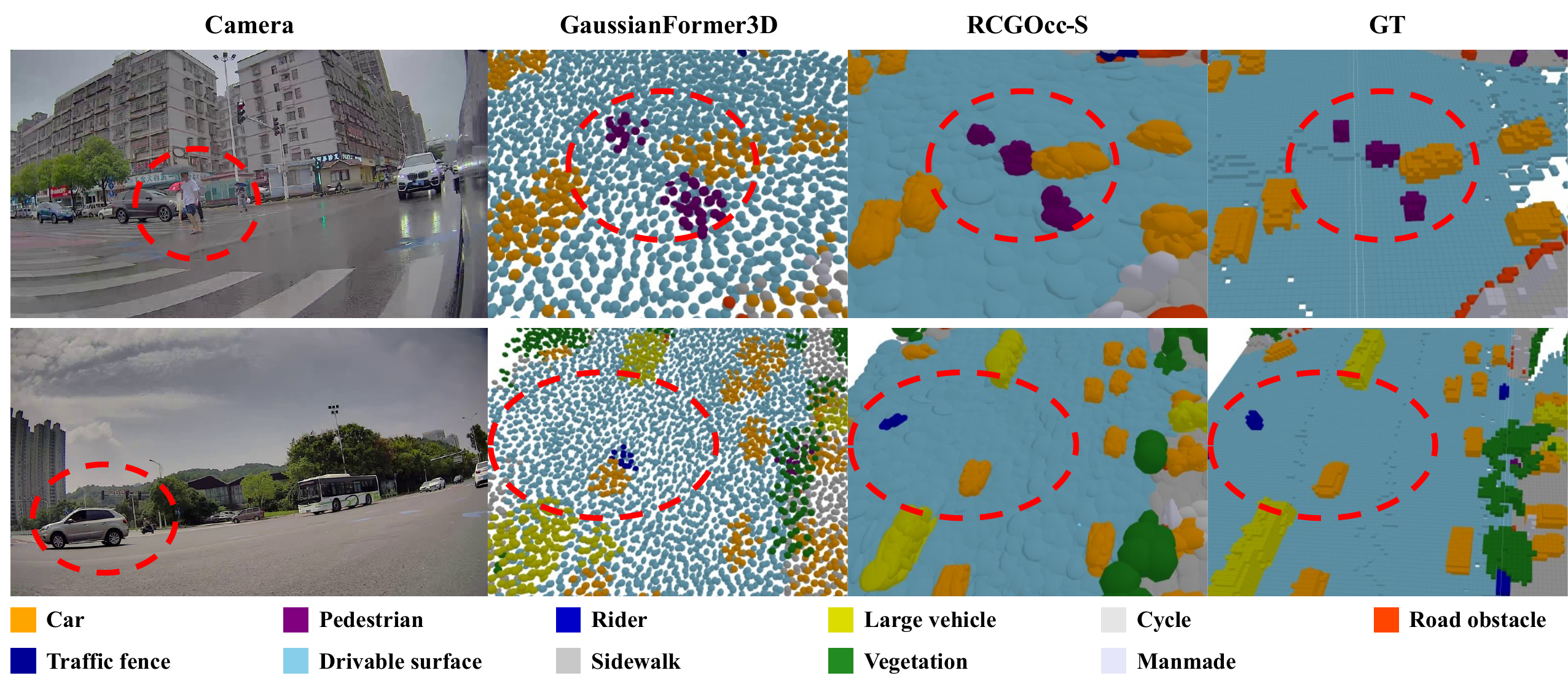}
    \caption{Qualitative comparison of Gaussian distributions on the OmniHD-Scenes test set. 
    RCGOcc-S is the single-frame variant of RCGOcc, enabling a fair comparison with GaussianFormer3D. 
    Red dashed circles indicate regions containing compact foreground objects.
    }
\label{fig:gaussianformer3d}
\end{figure*}

\paragraph{Qualitative Analysis of Gaussian Allocation.}
Fig.~\ref{fig:gaussianformer3d} compares the final-layer Gaussian distributions of GaussianFormer3D~\cite{gaussianformer3d} and RCGOcc-S on the OmniHD-Scenes test set.
RCGOcc-S denotes the single-frame variant of RCGOcc and is used for a fair comparison with GaussianFormer3D, which also operates on a single frame.
GaussianFormer3D distributes Gaussians relatively uniformly across the scene, whereas RCGOcc-S assigns finer Gaussians to compact foreground objects and coarser Gaussians to background regions.

\paragraph{Qualitative Results on Occ3D-nuScenes.}
\begin{figure*}[!t]
    \centering
    \includegraphics[width=0.85\textwidth]{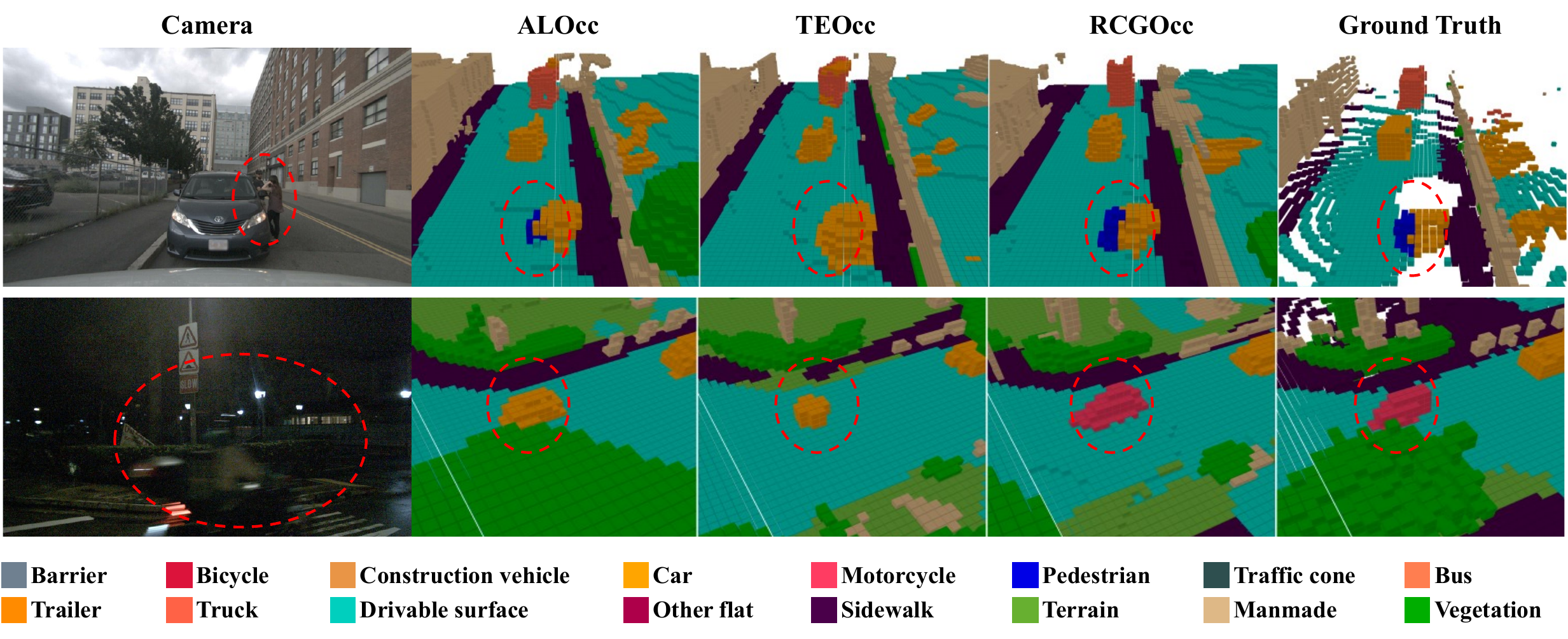}
    \caption{Qualitative comparison on the Occ3D-nuScenes validation set. Red dashed circles highlight challenging foreground regions.}
\label{fig:qual_nusc}
\end{figure*}

Fig.~\ref{fig:qual_nusc} presents qualitative comparisons with ALOcc and TEOcc on the Occ3D-nuScenes validation set. 
In the highlighted regions, RCGOcc more accurately identifies foreground objects and their semantic classes, whereas the compared methods exhibit missing or misclassified predictions.

\end{document}